\pdfoutput=1
\documentclass{article}

\usepackage[preprint]{neurips_2026}

\usepackage[utf8]{inputenc}
\usepackage[T1]{fontenc}
\usepackage{hyperref}
\usepackage{url}
\usepackage{booktabs}
\usepackage{amsfonts,amsmath,amssymb}
\usepackage{microtype}
\usepackage{xcolor}
\usepackage{enumitem}
\usepackage{makecell}
\usepackage{multirow}

\hypersetup{colorlinks=true,linkcolor=blue!50!black,citecolor=blue!50!black,urlcolor=blue!50!black,
  pdftitle={ClockRace on TGB-Seq: Exact Paths and Walks for Predicting Unseen Temporal Links},
  pdfauthor={Tero Keski-Valkama}}

\newcommand{\codeurl}{\url{https://github.com/Hypersleep-ai/clockrace-tgb-seq}}
\newcommand{\pmsd}[2]{#1\,{\scriptsize$\pm$\,#2}}

\title{ClockRace on TGB-Seq: Exact Paths and Walks\\for Predicting Unseen Temporal Links}

\author{Tero Keski-Valkama\\
  Hypersleep (hypersleep.ai)\\
  \texttt{tero.keski-valkama@hypersleep.ai}}

\begin{document}

\maketitle

\begin{abstract}
When a reader adds a link to a Wikipedia page or a patent cites earlier work, the destination often has no
previous link from that source. Can a small model rank it using earlier events alone? We evaluate ClockRace
on six TGB-Seq datasets with the official test negatives and Evaluator. Against the strongest comparable results
we found by 13 December 2026, every seed is ahead on three tasks and behind on three. Test mean reciprocal
rank over three seeds is 0.7634 on Patent against 0.7138 for Temporal Sheaf Neural Networks, 0.6830 on GoogleLocal
against 0.6777 for CRAFT-Improved and 0.8799 on WikiLink against 0.8623 for a directional personalized PageRank
mixture. SeqFilter leads on Flickr, YouTube and Taobao by 0.1234, 0.1114 and 0.0727. ClockRace uses event times
and exact counts on paths or masses of walks. Only eight of 101 candidates receive its deep refinement. This
stage costs 19.65 million multiply-adds per query versus 200.9 million if applied to every candidate. It
improves validation rank on all six tasks. Each model has about 448,000 parameters, trains on four CPU cores
and uses no node or edge attributes, external data or pretrained weights.
\end{abstract}

\section{Introduction}
\label{sec:intro}

TGB-Seq~\citep{yi2025tgbseq} is curated to minimise repeated edges, to test what temporal graph models learn when they
cannot rely on repetition. On Patent, GoogleLocal, Flickr, YouTube and WikiLink, no validation query asks for a
destination its source has linked to before; on Taobao, 19.6\% do. ClockRace~\citep{keskivalkama2026clockrace} races the
candidates of a query on causes read from sparse, strictly causal records of the event history. Here it races on the
evidence that remains when repetition is gone: exact co-citation paths, exact multi-step walk masses with learned clocks,
and deep race levels woken for the few candidates that matter. Table~\ref{tab:main} gives the results. All 18 models fit on training data with validation selection.
The other two datasets, ML-20M and Yelp, lie outside this comparison. In particular, a separate ML-20M experiment
refits on validation data. No result from it enters these tables.

\begin{table}[t]
\caption{TGB-Seq test mean reciprocal rank (MRR) on every query. ClockRace uses the official negatives and
Evaluator. We give mean and sample standard deviation over three seeds. The official leaderboard prints percentages.
$\Delta$ is our mean less the strongest comparable result found by 13 December 2026, before rounding. The last column
counts our seeds above that result.}
\label{tab:main}
\centering
\small
\setlength{\tabcolsep}{5pt}
\begin{tabular}{llllcc}
\toprule
Dataset & \makecell[l]{Leaderboard\\best entry} & \makecell[l]{Strongest published\\comparison} & \makecell[l]{ClockRace\\(ours)} & $\Delta$ & Ahead \\
\midrule
Patent & \makecell[l]{JODIE\\\pmsd{0.2460}{0.0038}} & \makecell[l]{TSNN\\\pmsd{0.7138}{0.0003}} & \textbf{\pmsd{0.7634}{0.0096}} & $+$0.0496 & 3/3 \\
\addlinespace
GoogleLocal & \makecell[l]{TGN\\\pmsd{0.5413}{0.0197}} & \makecell[l]{CRAFT-Improved\\\pmsd{0.6777}{0.0017}} & \textbf{\pmsd{0.6830}{0.0015}} & $+$0.0053 & 3/3 \\
\addlinespace
Flickr & \makecell[l]{DyGFormer\\\pmsd{0.4958}{0.0287}} & \makecell[l]{SeqFilter\\\pmsd{0.8902}{0.0052}} & \pmsd{0.7668}{0.0011} & $-$0.1234 & 0/3 \\
\addlinespace
YouTube & \makecell[l]{GraphMixer\\\pmsd{0.5887}{0.0012}} & \makecell[l]{SeqFilter\\\pmsd{0.8715}{0.0028}} & \pmsd{0.7601}{0.0022} & $-$0.1114 & 0/3 \\
\addlinespace
WikiLink & \makecell[l]{TGN\\\pmsd{0.6294}{0.0216}} & \makecell[l]{PPR, directional mix\\0.8623} & \textbf{\pmsd{0.8799}{0.0007}} & $+$0.0176 & 3/3 \\
\addlinespace
Taobao & \makecell[l]{TGN\\\pmsd{0.6028}{0.0054}} & \makecell[l]{SeqFilter\\\pmsd{0.8344}{0.0011}} & \pmsd{0.7617}{0.0018} & $-$0.0727 & 0/3 \\
\bottomrule
\end{tabular}
\end{table}

\paragraph{Contributions.}
\begin{itemize}[leftmargin=1.2em,itemsep=1pt,topsep=2pt]
\item \textbf{Results.} The six rankings separate the tasks where ClockRace leads from those where the same
approach leaves substantial room for improvement. Each test result comes from a single evaluation of three
seeds after selection on validation (Appendix~\ref{app:reads}).
\item \textbf{Method.} A race over each query's candidates whose causes include exact path and walk evidence. Its
walk level starts from time-decay personalized PageRank (PPR)~\citep{page1999pagerank,fei2026ppr}, a strong
training-free method on TGB-Seq, and learns a clock for each walk step (Section~\ref{sec:method}).
\item \textbf{Sparse depth.} Deep race levels run for 8 of the 101 candidates of a query. They cost 19.65 million
multiply-adds per query, against 200.9 million if every candidate were woken, and they add 0.0007 to 0.014
validation MRR (Section~\ref{sec:analysis}).
\item \textbf{Code.} One script per dataset reproduces the selected fits and their evaluation at \codeurl.
\end{itemize}

\section{Results}
\label{sec:results}

All six ClockRace scores beat the best entries on the
\href{https://tgb-seq.github.io/leaderboard}{official leaderboard}, checked on 13 December 2026.
The comparison with published results in Table~\ref{tab:main} gives a different answer on three tasks.
SeqFilter~\citep{xu2026seqfilter} exceeds even our strongest seed by 0.1227 on Flickr, 0.1101 on YouTube and
0.0714 on Taobao. Of the three leads, the largest is on Patent, where the model completes reference lists.
Table~\ref{tab:published} gives further comparisons.

\paragraph{Margins.} Our lowest seed is ahead of the published mean by 0.0385 on Patent, 0.0041 on
GoogleLocal and 0.0170 on WikiLink. The standard error over queries for a single seed is 0.0005 (Patent),
0.0018 (GoogleLocal), 0.0004 (Flickr), 0.0008 (YouTube) and 0.0002 (WikiLink and Taobao).
These errors describe variation within a run. The standard deviations in the tables describe variation
between runs. On GoogleLocal our advance over TSNN on 2 December was 0.0192. The subsequent
CRAFT-Improved result reduces the margin to 0.005328, just short of the 0.0054 threshold we had set for a
new claim. All three of our scores remain higher (Appendix~\ref{app:seeds}).

\paragraph{What information is available?}
\begin{itemize}[leftmargin=1.2em,itemsep=1pt,topsep=2pt]
\item \textbf{SeqFilter} reports a chronological split and 100 negatives per positive
\citep[Sec.~4.1, Table~2 and Appendix~B.3]{xu2026seqfilter}. We use its published MRR.
The paper does not identify the individual negative draws, so we cannot make a paired comparison.
\item \textbf{CRAFT-Improved}~\citep{craftimproved2026} combines CRAFT with structural scores.
The public run summaries report the official test queries, candidate sets and average tie ranks.
We use its higher three-seed mean on GoogleLocal, with 32 training negatives.
\item \textbf{TSNN} scores all queries of a timestamp from one snapshot of earlier events, observes them only after
scoring, evaluates frozen weights, and disables node and event features on TGB-Seq (its supplement's run manifest).
\item \textbf{CL-DGFM} conditions on strictly earlier interactions and on labelled context from the training split,
with a pretrained tabular backbone (TabICLv2) trained further only on synthetic interaction streams, and no attributes.
\item \textbf{Time-decay PPR} and its directional mix are training-free, with parameters selected on validation. They
read the history before each query's timestamp, and on GoogleLocal and Taobao before each timestamp-aligned batch
(target sizes 256 and 2,048 queries respectively, keeping time ties together).
\item \textbf{TCSD} reads the earlier interactions of both endpoints with features off, trained on the training split and
selected on validation; its released code and README load the benchmark's test negatives (repository commit 16c1c36).
\end{itemize}
ClockRace reads the events strictly before the query time, with the snapshot restrictions of
Section~\ref{sec:protocol}. It reads no node or edge attributes, including the feature files on GoogleLocal.

\paragraph{A time filter can still admit future information.}
The public TWGem logs~\citep{twgem2026} give GoogleLocal MRR 0.6991, 0.6938 and 0.6974 at the default
Euclidean setting. These runs load all splits at once. A cutoff restricts the events a backward walk can
choose. The released exponential sampler~\citep{tempest2026} also uses each node's first and last times in
the loaded graph to scale its probabilities. Consider a node with one event at each of times 0, 1 and $T$,
queried at time 2, with $T>2$. At the default scale of 300, the odds of time 1 against time 0 are
$\exp(300/T)$. Moving only the future event from 300 to 600 changes those odds from $e$ to $\sqrt e$.
We therefore keep these results separate from the comparison with strictly earlier information.
The run with both walk biases set to uniform scores 0.6194.

\begin{table}[t]
\caption{Selected test MRR comparisons. The first column of scores lists SeqFilter and the second its
reported TPNet baseline~\citep[Table~2]{xu2026seqfilter}. Both are percentages divided by 100.
The remaining columns show additional published results and the strongest entry on the official leaderboard
\citep{yi2025tgbseq}. A dash marks an entry omitted from this table.}
\label{tab:published}
\centering
\footnotesize
\setlength{\tabcolsep}{4pt}
\begin{tabular}{lrrrrrr}
\toprule
Dataset & SeqFilter & TPNet & CRAFT-Improved & TSNN & CL-DGFM & Board \\
\midrule
Patent      & 0.4568 & 0.2972 & ---    & 0.7138 & ---    & 0.2460 \\
GoogleLocal & 0.4752 & 0.3520 & 0.6777 & 0.6638 & ---    & 0.5413 \\
Flickr      & 0.8902 & 0.7291 & 0.7466 & 0.6943 & 0.7611 & 0.4958 \\
YouTube     & 0.8715 & 0.7267 & 0.6964 & 0.6541 & 0.7147 & 0.5887 \\
WikiLink    & 0.7599 & 0.6578 & ---    & 0.7664 & ---    & 0.6294 \\
Taobao      & 0.8344 & 0.6703 & ---    & 0.7071 & ---    & 0.6028 \\
\bottomrule
\end{tabular}
\end{table}

The TSNN column uses the authors' revised results~\citep{anon2026tsnn}, and the CL-DGFM column
uses the authors' interaction experiments~\citep{ma2026cldgfm}. On WikiLink the authors of time-decay
PPR~\citep{fei2026ppr} report 0.8616 and a directional mixture at 0.8623. TCSD~\citep{xu2026tcsd}
reports 0.6624 on GoogleLocal and 0.7334 on Taobao. Two other reference points on Taobao are
MambaTG~\citep{nguyen2026mambatg} at 0.7306 and time-decay PPR at 0.7181. We exclude scores withdrawn
by the benchmark authors after their earlier-edge fix in March 2025 and distinguish full-test results
from TSNN's training-free check on 5,000 of the 683,323 Patent queries.

\section{Method}
\label{sec:method}

A query $(s, t)$ asks which destination the source $s$ links to at time $t$. The candidates $\mathcal{C}$ are the true
destination and its 100 negatives. The history $\mathcal{H}_{<t}$ holds every event $(u, v, \tau)$ with $\tau < t$:
training, validation and earlier test events, and Patent's released history rows. All reads below are computed from
$\mathcal{H}_{<t}$, identically for every candidate.

\subsection{The race}

Each candidate $c$ has a log-hazard $\eta(c)$, a sum of causes. The candidates' clocks fire at exponential times with
rates $e^{\eta(c)}$, and the predicted probability that $c$ is the destination is the probability that its clock fires
first~\citep{yellott1977luce}:
\begin{equation}
p(c \mid s, t) = \frac{\exp \eta(c)}{\sum_{c' \in \mathcal{C}} \exp \eta(c')}.
\end{equation}
Training minimises the cross-entropy of the true destination against 50 competitors drawn as TGB-Seq draws its negatives:
uniformly over the destination ID range and redrawn if equal to the true destination. The softmax gives every
competitor its share of the gradient.

\subsection{Reads}

\begin{itemize}[leftmargin=1.2em,itemsep=1pt,topsep=2pt]
\item \textbf{Satiation:} whether $(s, c)$ was linked before $t$. The readout learns its sign from the training queries:
on five datasets no validation positive repeats an earlier pair, while on Taobao 19.6\% do.
\item \textbf{Reciprocity} (Patent, Flickr, YouTube, WikiLink, whose sources and destinations share one node set):
whether $(c, s)$ was linked before $t$.
\item \textbf{Popularity clocks:} the number of events into $c$ in windows of $T/256$, $T/32$ and $T/4$ before $t$, where
$T$ is the time span of the training split, and in the whole history; on Patent, Flickr, YouTube and WikiLink also $c$'s
total degree.
\item \textbf{Ages and activity:} the time since $c$'s last event and since $s$'s last event, and $s$'s number of events.
\item \textbf{Transitions:} for each of $s$'s five newest destinations $x_j$, the number of completed transitions
$x_j \to c$ (consecutive destinations of any one source), separately and summed.
\item \textbf{Path counts} (Patent): exact counts of capped two-hop paths through the undirected history ($s$'s 16
newest neighbours, then each neighbour's 32 newest neighbours) and capped co-citation paths
$s \to x \leftarrow u \to c$ ($s$'s 8 newest citations $x$, each $x$'s 16 newest citing patents $u$,
each $u$'s 16 newest citations). Both second hops exclude $s$ after truncation, without replacing it.
\end{itemize}
Each read is a lookup in per-node event lists sorted by time, so a query never touches an event at or after $t$.
Counts enter as $\log(1 + n)$ and ages as $\log(1 + a / (T/1024))$, each standardised with its mean and standard deviation
over the candidates of the newest 4,096 training queries. A readout with two hidden layers of 64 GELU units maps a candidate's reads to
its log-hazard.

\subsection{The walk level (GoogleLocal, Flickr, YouTube, WikiLink, Taobao)}
\label{sec:walk}

Capped path counts reach only 18--32\% of the true destinations on GoogleLocal, Flickr and YouTube. The walk level reads
the whole history graph. From a snapshot of all events before a time $t' \le t$, it builds an undirected graph without
self-loops. A pair $(u, v)$ carries the weight $a_{uv}$, the sum (GoogleLocal, WikiLink) or the maximum (Flickr, YouTube,
Taobao) over its events of an age clock $2^{-(t' - \tau)/h}$ with half-life $h$: no decay on GoogleLocal and WikiLink,
7 days on Flickr, 14 days on YouTube and 1 day on Taobao. With the move probabilities $P = D^{-1} A$, the walk mass at
step $l$ is $w_l(c) = (e_s P^l)_c$. We compute it exactly at the candidates. On GoogleLocal, Flickr and YouTube, sparse
products give the first two steps, dense products over the whole graph the following steps, and the last step is taken
only at the candidates. On WikiLink and Taobao, sparse products over the nodes that hold the source's mass give the first
steps, and the third step is taken only at the candidates; Taobao's masses at steps 4 and 5 are also computed exactly at
the candidates. The transition walk averages $n(x_j \to c)/n(x_j \to \cdot)$ over those of
$s$'s five newest destination slots with a positive denominator. We set this mean $\pi(c)$ to zero if none qualify.

With a restart probability $\alpha$ and $L$ steps, the training-free score
\begin{equation}
m_0(c) = \alpha \sum_{l=1}^{L-1} (1-\alpha)^l\, w_l(c) + (1-\alpha)^L\, w_L(c) + \beta\, \pi(c)
\end{equation}
is finite-step time-decay PPR~\citep{page1999pagerank,fei2026ppr} at the candidates, plus the transition walk. We use the aggregation and half-life from time-decay PPR
and select $\alpha$, $L$, $\beta$ and ordering on validation (Appendix~\ref{app:hyper}). The learned walk level replaces
these fixed coefficients by a learned clock per step and per relation,
\begin{equation}
m(c) = \sum_{l=1}^{L} \operatorname{softplus}(\theta_l)\, w_l(c) + \operatorname{softplus}(\theta_\beta)\, \pi(c),
\end{equation}
initialised at the selected training-free coefficients (a zero coefficient starts at 2\% of the largest), and adds $g \log(m(c) + \epsilon)$ to the log-hazard through a
gate $g$ initialised at zero. The readout also receives $\log(w_l(c)+\epsilon)$, $\log(\pi(c)+10^{-9})$ and
$\log(m_0(c)+\epsilon)$ with $\epsilon=10^{-12}$.
On Taobao the learned walk level runs five steps, chosen on validation; its clocks start at the three-step training-free
selection, with steps 4 and 5 at the 2\% floor.

\paragraph{Snapshots.} Flickr, YouTube and WikiLink have few distinct timestamps in validation and test (Flickr 29 and
23, YouTube 15 and 13, WikiLink 111 and 96 days), so every timestamp gets its own snapshot with $t' = t$: every event
before the query time. GoogleLocal's and Taobao's timestamps are fine-grained, so their queries are grouped in
batches targeting 256 and 2,048 queries respectively. We extend each batch through the final time tie.
The last batch can be shorter. Each snapshot ends before its first query, so the walk can omit some
eligible events. Training follows the same rule.

\subsection{Deep race levels}
\label{sec:deep}

The race ranks 51 candidates in training and 101 at evaluation. Its eight best candidates are woken for a deep stage that reads the event sequences
directly.
\begin{itemize}[leftmargin=1.2em,itemsep=1pt,topsep=2pt]
\item \textbf{Event slots:} the 16 newest events of the source and the 8 newest events of each woken candidate before $t$
(on GoogleLocal and Taobao a user's events and an item's users; on the other datasets events in either direction). Each
slot carries its role, its age as $\log$ and through five exponential clocks with time constants $T \cdot \{1/4096, 1/512,
1/64, 1/8, 1\}$, and its counterparty's own reads: activity as source and as destination, last-event age and recent
popularity.
\item \textbf{Cross reads:} for each slot, toward the other endpoint of the query: whether the slot's counterparty and that
endpoint were linked before $t$ in either direction, the transitions between them in either direction, whether they are
the same node, and how many slots on the other side share the counterparty. The source slots' cross reads enter the keys
and values that the candidate stack reads.
\item \textbf{Levels:} a source stack of 4 levels over a source token and the source slots, and a candidate stack of 4
levels over a pair token and the candidate slots, which also read the source stack's tokens at the same level. Each level
is a race among slots in 4 heads of width 16: a slot wins with probability proportional to
$\exp(q^\top k / 4 + b)$, and the level reads the expected value of the winner, the probability-weighted sum of the slots' values, which is
multi-head attention~\citep{vaswani2017attention}
with additive biases. The biases are learned per head for the time separation of the two slots (32 logarithmic buckets),
for a shared counterparty and for the pair of token types, in the manner of relative position
biases~\citep{raffel2020t5}. Each level adds its read and a refiner (a two-layer map of width 256) to the token states
through pre-norm residual updates; the model width is 64.
\item \textbf{Readout:} the pair token starts from the candidate's standardised race reads; its final state passes
through a layer norm and a linear head initialised at zero~\citep{bachlechner2021rezero}, whose output is added to the
woken candidate's log-hazard.
\end{itemize}
Training therefore starts exactly at the race. Candidates that are not woken keep their race score, and the softmax over
all candidates still trains the deep stage against every competitor.

\subsection{Training}

\begin{itemize}[leftmargin=1.2em,itemsep=1pt,topsep=2pt]
\item \textbf{The race:} Adam~\citep{kingma2015adam} with learning rate 0.002, three epochs over the newest training
queries (Patent 1.5 million, GoogleLocal 100,000, Flickr and YouTube 500,000, WikiLink and Taobao 1 million), chunks of
1,024 queries; the epoch with the best validation MRR is kept.
\item \textbf{The deep stage.} Starting from the race, we train two epochs with fresh competitors in
chunks of 256. We use its newest 500,000 training queries, except on GoogleLocal where only 100,000
enter the race and the cap of 200,000 therefore retains 100,000. AdamW~\citep{loshchilov2019adamw}
updates the race at 0.002 without weight decay and the deep levels at $0.001\min(1,i/2000)$
on step $i$ starting at 1, with weight decay $10^{-4}$. GoogleLocal reaches 0.000391 at step 782.
Each group is clipped to gradient norm 1. We keep the epoch with highest validation MRR.
\item \textbf{Determinism:} the deep stage runs with PyTorch's deterministic algorithms. Before the test read, each saved
model re-scored its validation ranks exactly.
\end{itemize}

\paragraph{Patent's training queries.} TGB-Seq gives each validation and test patent the first half of its reference list
as history (at $T_p - 2$\,s, where $T_p$ is the patent's timestamp), the next quarter as validation ($T_p - 1$\,s) and the
rest as test ($T_p$). Training patents cite everything at $T_p$, so a training query would see none of its own patent's
other references. We re-time each training patent's reference list the same way and use its second half as training
queries. This changes training rows only.

\section{Protocol}
\label{sec:protocol}

\begin{itemize}[leftmargin=1.2em,itemsep=1pt,topsep=2pt]
\item \textbf{Data and evaluation.} The TGB-Seq CSV files (source, destination, time, split) from the Hugging Face hub at
pinned revisions, checked by SHA-256; the official test negatives (100 per test edge); the official Evaluator of the
TGB-Seq package 0.1.2, which scores a tie as the mean of the optimistic and pessimistic rank; every test query (Patent
683,323, GoogleLocal 43,546, Flickr 609,679, YouTube 232,865, WikiLink 3,073,045, Taobao 2,406,071).
\item \textbf{Validation negatives.} TGB-Seq publishes test negatives only. Its sampler defaults to seed 0,
drawing validation and test negatives from one random stream. We use a separate seed (20261130)
and the same sampler for 100 validation negatives per edge.
\item \textbf{Information.} A query at time $t$ reads every event before $t$ and none at or after it: training,
validation and earlier test events, and Patent's history rows (the walk level on GoogleLocal and Taobao reads less, from
batch-start snapshots). No node or edge features, external data or pretrained models. Weights are fixed after training;
the event history continues through validation and test.
\item \textbf{Seeds.} Three seeds (0, 1, 2), each training both stages from its own initialisation and competitor draws.
The variants were chosen on seed 0's validation; seeds 1 and 2 run the chosen configuration.
\item \textbf{Test reads.} Each dataset had one registered evaluation of the three fixed seeds on the
official negatives (Appendix~\ref{app:reads}). During development we discarded held-out rows from
the shared CSV. On Patent, 47 test queries include the positive among the negatives. We kept all
47 duplicates. The Evaluator gives equal scores their average rank. The other datasets have no such duplicates.
\end{itemize}

\section{What carries the results}
\label{sec:analysis}

Table~\ref{tab:ablation} follows each model from the training-free score to the final model on validation.

\begin{table}[t]
\caption{Validation MRR (our validation negatives). Seed~0 screens the variants; the last column is the three-seed mean
of the reported models. Training-free: on Patent the best fixed combination of satiation, transitions and path counts,
on GoogleLocal, Flickr, YouTube and WikiLink the walk score $m_0$ with satiation first, and on Taobao the three-step walk
score with linked pairs first (time-decay PPR's own five-step configuration reads 0.7164 there, from the same masses). On Patent, the seed-0
screen (0.6991) ran on PyTorch's default kernels, which are not run-to-run deterministic. The reported seed-0 model is its
deterministic refit, 0.6988 (Appendix~\ref{app:seeds}).}
\label{tab:ablation}
\centering
\small
\begin{tabular}{lccccc}
\toprule
Dataset & Training-free & Race, base reads & \makecell{+ path or\\walk level} & \makecell{+ deep levels\\(seed 0)} & \makecell{Reported models\\(3 seeds)} \\
\midrule
Patent & 0.6620 & 0.3455 & 0.6849 & 0.6991 & 0.6981 \\
GoogleLocal & 0.6923 & 0.2721 & 0.6969 & 0.7031 & 0.7033 \\
Flickr & 0.7554 & 0.5891 & 0.7739 & 0.7803 & 0.7810 \\
YouTube & 0.7629 & 0.6490 & 0.7953 & 0.8091 & 0.8082 \\
WikiLink & 0.8696 & 0.6007 & 0.8817 & 0.8824 & 0.8828 \\
Taobao & 0.6821 & 0.5403 & 0.7466 & 0.7540 & 0.7532 \\
\bottomrule
\end{tabular}
\end{table}

\paragraph{Exact path and walk evidence carries most of the score.} The base reads alone give 0.35, 0.27, 0.59, 0.65,
0.60 and 0.54. Adding the co-citation paths (Patent) or the walk level (the other datasets) lifts them to 0.68, 0.70,
0.77, 0.80, 0.88 and 0.75. Completing a patent's reference list is co-citation: the capped co-citation and two-hop reads
reach 62.7\% of Patent's validation positives, which the training-free score ranks at 0.998 MRR, against 0.098 for the
rest. The learned race gains 0.023 over the training-free capped paths on Patent and, over the corresponding walks, 0.005 on GoogleLocal, 0.0185 on Flickr,
0.032 on YouTube and 0.012 on WikiLink. A separate training-free walk on Patent scored 0.7654 on validation
before the test read. We evaluated the registered path model. On Taobao the five-step learned walk leads time-decay PPR's own five-step
configuration, computed from the same masses, by 0.030 (paired standard error 0.0001).

\paragraph{Refining a shortlist improves all six rankings.} Waking the deep levels for the race's eight best candidates adds 0.014
on Patent, 0.006 on GoogleLocal and Flickr, 0.014 on YouTube, 0.0007 on WikiLink and 0.007 on Taobao (seed~0; paired
standard errors 0.00015, 0.0005, 0.00015, 0.00024, 0.00005 and 0.00007). The true destination is among the eight woken
candidates for 74\%, 89\%, 93\%, 89\%, 96\% and 88\% of the validation queries. In the test read, removing the deep
correction from each final model gives 0.7475, 0.6799, 0.7552, 0.7489, 0.8779 and 0.7546. The deep correction improves these test scores on all six tasks.
The ordering against the leading references in Table~\ref{tab:main} is unchanged by removing it.
On Flickr the improvement is enough to pass CL-DGFM. A gap of 0.1234 to SeqFilter remains.

\paragraph{Cost.} The models have 447,590 (Patent), 448,511 (GoogleLocal), 447,985 (Flickr), 448,247 (YouTube), 447,985
(WikiLink) and 447,987 (Taobao) parameters, of which the race uses 5,441, 5,900, 5,638, 5,768, 5,638 and 5,640, and the
deep levels the rest. The source stack and its shared key and value projections use 4,059,648 multiply-adds
per query. Each additional candidate costs 1,948,864 to 1,949,312. These counts cover linear maps and attention
products at the stated slot lengths. They exclude the race, walks, scalar functions and data movement.
Eight candidates cost about 19.65 million multiply-adds. Everything ran on CPU, on four cores of an Intel Core Ultra 7 265 per
run, with at most four threads. One seed's deep-stage fit took 1.6 to 4.9 hours. The three original runs, including validation
rechecks and test evaluation, took 15.2 hours for Patent, 9.9 for GoogleLocal, 10.9 for Flickr, 17.7 for YouTube, 64.4 for
WikiLink and 58.2 for Taobao, with a peak resident memory of 21.1\,GB (WikiLink). On WikiLink and Taobao the exact walks
over the training, validation and test queries take about half and two thirds of the time.

\section{Conclusion}

ClockRace ranks the next reference on Patent and the next added link on WikiLink more accurately than
the strongest published methods we found by 13 December 2026. On GoogleLocal all three runs are ahead
of CRAFT-Improved, by a smaller margin than our threshold for a new claim on the mean. SeqFilter leads
on Flickr, YouTube and Taobao. Refining only eight candidates improves validation MRR on every dataset
with 9.8\% of the refinement arithmetic for all 101. The cost comparison applies to the deep
levels. Computing the underlying exact walks remains a major cost on WikiLink and Taobao.

\bibliographystyle{plainnat}
\bibliography{refs}

\begin{thebibliography}{18}
\providecommand{\natexlab}[1]{#1}
\providecommand{\url}[1]{\texttt{#1}}
\expandafter\ifx\csname urlstyle\endcsname\relax
  \providecommand{\doi}[1]{doi: #1}\else
  \providecommand{\doi}{doi: \begingroup \urlstyle{rm}\Url}\fi

\bibitem[Anonymous(2026)]{anon2026tsnn}
Anonymous.
\newblock Temporal sheaf neural networks: Coordinate-consistent memory for link
  prediction across temporal graphs.
\newblock ICLR 2027 submission 26625, OpenReview
  \url{https://openreview.net/forum?id=8lOW2elyUS}, 2026.
\newblock Revision of 19 November 2026; TGB-Seq test MRR from its Table~2, also
  posted in its authors' public comment of 17 November 2026.

\bibitem[{ashfaq1701}(2026{\natexlab{a}})]{tempest2026}
{ashfaq1701}.
\newblock {Tempest}: time weights for temporal random walks.
\newblock \url{https://github.com/ashfaq1701/tempest}, 2026{\natexlab{a}}.
\newblock Revision c30cf1c622, \texttt{tempest/src/graph/node\_edge\_index.cu},
  lines 1038--1047 and 1089--1095.

\bibitem[{ashfaq1701}(2026{\natexlab{b}})]{twgem2026}
{ashfaq1701}.
\newblock {TWGem}: Temporal walk geometric embedding.
\newblock \url{https://github.com/ashfaq1701/TWGem}, 2026{\natexlab{b}}.
\newblock Experiment logs at revision 2808d3ebcc, GoogleLocal Euclidean
  defaults and the uniform-bias run. See also the full graph ingestion and walk
  settings at revision f767ab2838.

\bibitem[Bachlechner et~al.(2021)Bachlechner, Majumder, Mao, Cottrell, and
  McAuley]{bachlechner2021rezero}
Thomas Bachlechner, Bodhisattwa~Prasad Majumder, Henry Mao, Gary Cottrell, and
  Julian McAuley.
\newblock {ReZero} is all you need: Fast convergence at large depth.
\newblock In \emph{Proceedings of the Thirty-Seventh Conference on Uncertainty
  in Artificial Intelligence}, pages 1352--1361, 2021.

\bibitem[{CSKong-ruc}(2026)]{craftimproved2026}
{CSKong-ruc}.
\newblock {CRAFT-Improved}: Experiment 01, three-seed test results.
\newblock \url{https://github.com/CSKong-ruc/CRAFT-Improved}, 2026.
\newblock Revision 32cb3729b3, \texttt{improved/exp01/detail.csv}, accessed 13
  December 2026.

\bibitem[Fei et~al.(2026)Fei, Zheng, Yi, and Wei]{fei2026ppr}
Yuzhang Fei, Yanping Zheng, Lu~Yi, and Zhewei Wei.
\newblock Revisiting temporal link prediction through structural proximity.
\newblock arXiv:2610.38385v2; also ICLR 2027 submission 30124, OpenReview
  \url{https://openreview.net/forum?id=f9ys7RS1iT}, 2026.

\bibitem[Keski-Valkama(2026)]{keskivalkama2026clockrace}
Tero Keski-Valkama.
\newblock {ClockRace}: Temporal graph prediction from addressed time-referenced
  records.
\newblock arXiv:2611.35910, 2026.

\bibitem[Kingma and Ba(2015)]{kingma2015adam}
Diederik~P. Kingma and Jimmy Ba.
\newblock Adam: A method for stochastic optimization.
\newblock In \emph{International Conference on Learning Representations}, 2015.

\bibitem[Loshchilov and Hutter(2019)]{loshchilov2019adamw}
Ilya Loshchilov and Frank Hutter.
\newblock Decoupled weight decay regularization.
\newblock In \emph{International Conference on Learning Representations}, 2019.

\bibitem[Ma et~al.(2026)Ma, Wang, He, Zhang, Wang, and Wang]{ma2026cldgfm}
Fuyuan Ma, Yili Wang, Xin He, Xin Zhang, Ying Wang, and Xin Wang.
\newblock A common language for dynamic graphs: Interaction tokenization
  enables foundation models.
\newblock arXiv:2611.03246v1, 2026.

\bibitem[Nguyen et~al.(2026)Nguyen, Luan, Zheng, and Chen]{nguyen2026mambatg}
Hong~Quan Nguyen, Sitao Luan, Yilun Zheng, and Lihui Chen.
\newblock {MambaTG}: Candidate-aware state space modeling for future link
  prediction on temporal graphs.
\newblock arXiv:2611.07569v1, 2026.

\bibitem[Page et~al.(1999)Page, Brin, Motwani, and Winograd]{page1999pagerank}
Lawrence Page, Sergey Brin, Rajeev Motwani, and Terry Winograd.
\newblock The {PageRank} citation ranking: Bringing order to the web.
\newblock Technical Report 1999-66, Stanford InfoLab, 1999.

\bibitem[Raffel et~al.(2020)Raffel, Shazeer, Roberts, Lee, Narang, Matena,
  Zhou, Li, and Liu]{raffel2020t5}
Colin Raffel, Noam Shazeer, Adam Roberts, Katherine Lee, Sharan Narang, Michael
  Matena, Yanqi Zhou, Wei Li, and Peter~J. Liu.
\newblock Exploring the limits of transfer learning with a unified text-to-text
  transformer.
\newblock \emph{Journal of Machine Learning Research}, 21\penalty0
  (140):\penalty0 1--67, 2020.

\bibitem[Vaswani et~al.(2017)Vaswani, Shazeer, Parmar, Uszkoreit, Jones, Gomez,
  Kaiser, and Polosukhin]{vaswani2017attention}
Ashish Vaswani, Noam Shazeer, Niki Parmar, Jakob Uszkoreit, Llion Jones,
  Aidan~N. Gomez, {\L}ukasz Kaiser, and Illia Polosukhin.
\newblock Attention is all you need.
\newblock In \emph{Advances in Neural Information Processing Systems}, 2017.

\bibitem[Xu et~al.(2026{\natexlab{a}})Xu, Chen, Li, Zhang, Lin, and
  Zhang]{xu2026tcsd}
Yuanyuan Xu, Yin Chen, Yingxuan Li, Wenjie Zhang, Xuemin Lin, and Ying Zhang.
\newblock A new perspective on target-conditioned structural dynamics for link
  prediction in dynamic graphs.
\newblock In \emph{The Fortieth Annual Conference on Neural Information
  Processing Systems}, 2026{\natexlab{a}}.
\newblock OpenReview \url{https://openreview.net/forum?id=YfsyoH7YFs}; test MRR
  from its Table~1.

\bibitem[Xu et~al.(2026{\natexlab{b}})Xu, Wu, Lin, Wen, Zhang, Chen, and
  Zhang]{xu2026seqfilter}
Yuanyuan Xu, Danni Wu, Xuemin Lin, Dong Wen, Wenjie Zhang, Lei Chen, and Ying
  Zhang.
\newblock Exploring sequential dynamics on temporal graphs via composite
  filtering.
\newblock In \emph{Proceedings of the ACM Web Conference 2026}, pages 487--498,
  2026{\natexlab{b}}.
\newblock \doi{10.1145/3774904.3792101}.
\newblock \url{https://doi.org/10.1145/3774904.3792101}.

\bibitem[Yellott(1977)]{yellott1977luce}
John~I. Yellott.
\newblock The relationship between {Luce's} choice axiom, {Thurstone's} theory
  of comparative judgment, and the double exponential distribution.
\newblock \emph{Journal of Mathematical Psychology}, 15:\penalty0 109--144,
  1977.

\bibitem[Yi et~al.(2025)Yi, Peng, Zheng, Mo, Wei, Ye, Zixuan, and
  Huang]{yi2025tgbseq}
Lu~Yi, Jie Peng, Yanping Zheng, Fengran Mo, Zhewei Wei, Yuhang Ye, Yue Zixuan,
  and Zengfeng Huang.
\newblock {TGB-Seq} benchmark: Challenging temporal {GNNs} with complex
  sequential dynamics.
\newblock In \emph{International Conference on Learning Representations}, 2025.
\newblock arXiv:2502.02975v3.

\end{thebibliography}

\appendix

\section{Per-seed results}
\label{app:seeds}

\begin{table}[h]
\caption{Validation MRR (our negatives) and test MRR (official negatives and Evaluator) of every seed, with the values
for the TGB-Seq leaderboard form: test mean and standard deviation (ddof\,=\,1).}
\label{tab:seeds}
\centering
\small
\begin{tabular}{llccccc}
\toprule
Dataset & Split & Seed 0 & Seed 1 & Seed 2 & Mean & SD \\
\midrule
Patent & Validation & 0.698775 & 0.697623 & 0.698012 & 0.698137 & 0.000586 \\
 & Test & 0.769131 & 0.768663 & 0.752278 & 0.763357 & 0.009598 \\
\addlinespace
GoogleLocal & Validation & 0.703080 & 0.702905 & 0.703946 & 0.703310 & 0.000558 \\
 & Test & 0.684712 & 0.682443 & 0.681809 & 0.682988 & 0.001526 \\
\addlinespace
Flickr & Validation & 0.780328 & 0.781892 & 0.780694 & 0.780971 & 0.000818 \\
 & Test & 0.765508 & 0.767516 & 0.767478 & 0.766834 & 0.001148 \\
\addlinespace
YouTube & Validation & 0.809103 & 0.808254 & 0.807349 & 0.808235 & 0.000877 \\
 & Test & 0.761272 & 0.761402 & 0.757496 & 0.760057 & 0.002219 \\
\addlinespace
WikiLink & Validation & 0.882402 & 0.883488 & 0.882420 & 0.882770 & 0.000622 \\
 & Test & 0.879808 & 0.880627 & 0.879337 & 0.879924 & 0.000653 \\
\addlinespace
Taobao & Validation & 0.754036 & 0.754407 & 0.751191 & 0.753211 & 0.001759 \\
 & Test & 0.762506 & 0.763016 & 0.759702 & 0.761741 & 0.001784 \\
\bottomrule
\end{tabular}
\end{table}

Patent test queries have more history, including validation citations. Test MRR is higher, but the
comparison does not isolate the effect of this extra history. On Taobao, even without the deep levels,
MRR increases on every seed from 0.746--0.747 on validation to 0.754--0.755 on test.

\section{Hyper-parameters}
\label{app:hyper}

Stars mark the selected options in the validation comparisons below. Walk aggregation and half-lives
follow time-decay PPR. We report the separate no-decay checks with their timing.

\begin{itemize}[leftmargin=1.2em,itemsep=2pt,topsep=2pt]
\item \textbf{Patent.} Race variant (validation MRR, seed 0): base reads 0.3455; + exact two-hop and co-citation path
counts* 0.6849; + a learned per-node identity term 0.4248; + both 0.6834. Within the capped-path model, deep levels
off 0.6849, on* 0.6991 (higher validation MRR).
\item \textbf{GoogleLocal.} Training-free walk: restart $\alpha \in \{0, 0.05, 0.1^*, 0.2, 0.3, 0.5\}$, steps 1--9 (9*),
transition weight $\beta \in \{0, 0.1^*, 0.3, 1\}$; sum without age decay.
Satiation first* 0.6923, walk score alone 0.6804. Race variant (seed 0): base reads 0.2721; + walk level with learned per-step clocks* 0.6969; + a learned
per-node identity term 0.2738; + both 0.6967. Deep levels (rule: higher on validation by more than three paired standard
errors): off 0.6969, on* 0.7031.
\item \textbf{Flickr.} Training-free walk: maximum, 7-day half-life. Satiation first* 0.7554,
reciprocity first 0.7374, walk score alone 0.7366. The no-decay check after the race fit
and before refinement gave 0.7355. $\alpha \in \{0, 0.05, 0.1^*, 0.2, 0.3, 0.5\}$, steps 1--3 (3*), $\beta \in \{0^*, 0.1, 0.3, 1\}$. Race variant
(seed 0): base reads 0.5891; + walk level with learned per-step clocks* 0.7739; + a learned per-node identity term
0.6736; + both 0.7695. Deep levels (same rule as GoogleLocal): off 0.7739, on* 0.7803.
\item \textbf{YouTube.} Training-free walk: maximum, 14-day half-life.
The no-decay check after fitting and before test gave 0.7330. $\alpha \in \{0, 0.05^*, 0.1, 0.2, 0.3, 0.5\}$, steps 1--5 (5*), $\beta \in \{0^*, 0.1, 0.3, 1\}$; ordering:
satiation first* (0.7629), reciprocity first (0.7602), walk score alone (0.7573). Race variant (seed 0): base reads 0.6490;
+ walk level with learned per-step clocks* 0.7953; + a learned per-node identity term 0.6628; + both 0.7881. Deep levels
(same rule): off 0.7953, on* 0.8091.
\item \textbf{WikiLink.} Training-free walk: $\alpha \in \{0, 0.1^*, 0.3\}$, steps 1--3 (3*), $\beta \in \{0^*, 0.3, 1\}$;
ordering: satiation first* (0.8696), reciprocity first (0.8690), walk score alone (0.8675); aggregation by sum without
age decay, as time-decay PPR selected it on this dataset. Race variant (seed 0): base reads 0.6007; + walk level with
learned per-step clocks* 0.8817. Deep levels (same rule): off 0.8817, on* 0.8824.
\item \textbf{Taobao.} Training-free walk: linked pairs first, ranked by walk* 0.682093 or by recency 0.682090,
walk score alone 0.6581.
$\alpha \in \{0^*, 0.1, 0.3\}$, steps 1--3 (3*), $\beta \in \{0, 0.3^*, 1\}$; aggregation by maximum with a 1-day
half-life, as time-decay PPR selected it on this dataset. Race variant at three walk steps (first 50,000 validation
queries, seed 0): base reads 0.5431; + walk level with learned per-step clocks* 0.6905; + a learned per-node identity term
0.5432; + both 0.6889. On those queries the three-step fit used 1,000,000 training
queries (0.6905) and the five-step fit* 500,000 (0.7479). This comparison changes both depth and training size.
With five steps and 1,000,000 training queries, on full validation, base reads 0.5403, + walk level 0.7466. Deep levels (same rule): off 0.7466, on* 0.7540.
\item \textbf{Fixed on every dataset.} Race: 3 epochs (best validation epoch kept), 50 competitors, readout width 64,
learning rate 0.002, the newest 1.5 million (Patent), 100,000 (GoogleLocal), 500,000 (Flickr, YouTube) or 1 million
(WikiLink, Taobao) training queries. Deep levels: 4 + 4 levels, width 64, 4 heads, refiner width 256, 16 source and 8
candidate event slots, active for 8 of 51 candidates in training and 8 of 101 at evaluation. Two epochs
(best validation epoch kept), target rate 0.001, linear warm-up over 2,000 steps. The newest 500,000
queries are used except on GoogleLocal (cap 200,000, effective 100,000, peak rate 0.000391).
\end{itemize}

\section{Test reads and reproduction}
\label{app:reads}

\paragraph{Test reads.} The registered scoring pass evaluated the three fixed seeds together. It ran for Patent and GoogleLocal on 2 December 2026, Flickr on 3 December, YouTube on 4 December,
WikiLink on 6 December and Taobao on 10 December 2026. Before each, every seed's saved model re-scored its validation MRR
exactly, and the downloaded test files matched the hub's SHA-256. No other configuration or seed in this report was
evaluated on test data, apart from the race-only values of Section~\ref{sec:analysis}: the same models with the deep
correction removed, computed in the same evaluation. The reproduction script evaluates the same task. It uses validation scores stored at fit time and
omits the separate recheck and exploratory screens.

\paragraph{Reproduction.} The repository \codeurl{} holds the code, the pinned data hashes and one script per dataset
that reproduces the selected three-seed fits and official evaluation. In a Python 3.14 environment:
\begin{verbatim}
python -m pip install -r requirements.txt
sh entries/Patent/run_three_seeds.sh
sh entries/GoogleLocal/run_three_seeds.sh
sh entries/Flickr/run_three_seeds.sh
sh entries/YouTube/run_three_seeds.sh
sh entries/WikiLink/run_three_seeds.sh
sh entries/Taobao/run_three_seeds.sh
\end{verbatim}
The recorded runs used Python 3.14.4, PyTorch 2.15.0, NumPy 2.5.4, pandas 3.0.6 and SciPy 1.18.1. The code is licensed
under the PolyForm Noncommercial License 1.0.0.

\paragraph{Use of AI assistance.} The author used AI coding agents based on large language models for implementation,
experiment execution, analysis and drafting. The reported results come from the registered runs described above.
The author takes responsibility for the content.

\end{document}